%% file: main.tex
\PassOptionsToPackage{hyperfootnotes=false}{hyperref}
\documentclass{article}

\usepackage{microtype}
\usepackage{graphicx}
\usepackage{subcaption}
\usepackage{booktabs}
\usepackage{multirow}
\usepackage{placeins}
\usepackage{stfloats}
\usepackage{tikz}
\usepackage[table]{xcolor}
\usepackage{longtable}
\usepackage{array}
\usepackage{pdflscape}
\usepackage{xurl}
\usepackage{hyperref}

\usepackage[preprint]{icml2027}
\hypersetup{pdftitle={ClipForest: Exploiting Anatomical Continuity for Visual Token Compression in 3D Medical Images},pdfauthor={Junyu Lu, Yueqin Diao, Hao Lin, Huihui Fang, Yanwu Xu},pdfsubject={Preprint}}
\makeatletter
\renewcommand{\Notice@String}{\textit{Preprint.}\enspace Code: \href{https://github.com/813Ender/ClipForest}{\texttt{github.com/813Ender/ClipForest}}}
\makeatother

\usepackage{amsmath}
\usepackage{amssymb}
\usepackage{mathtools}
\usepackage{amsthm}
\usepackage[capitalize,noabbrev]{cleveref}

\icmltitlerunning{ClipForest}

\begin{document}

\twocolumn[
  \icmltitle{ClipForest: Exploiting Anatomical Continuity for Visual Token Compression in 3D Medical Images}
  \begin{icmlauthorlist}
    \icmlauthor{Junyu Lu}{scut}
    \icmlauthor{Yueqin Diao}{scut}
    \icmlauthor{Hao Lin}{scut}
    \icmlauthor{Huihui Fang}{scut}
    \icmlauthor{Yanwu Xu}{scut,pazhou}
  \end{icmlauthorlist}
  \icmlaffiliation{scut}{South China University of Technology, Guangzhou, China}
  \icmlaffiliation{pazhou}{Pazhou Lab, Guangzhou, Guangdong, China}
  \icmlcorrespondingauthor{Yanwu Xu}{\href{mailto:ywxu@ieee.org}{ywxu@ieee.org}}
  \icmlkeywords{3D medical image understanding, visual token compression}
  \vskip 0.3in
]

\printAffiliationsAndNotice{}

\widowpenalty=10000
\clubpenalties 2 10000 0
\raggedbottom
\setlength{\dbltextfloatsep}{12pt plus 2pt minus 2pt}

\begin{abstract}

High-resolution 3D medical images produce long sequences of visual tokens, making inference costly for medical vision--language models.
Existing compression methods often select representative slices or prioritize salient tokens, overlooking the anatomical continuity across adjacent slices. Consequently, repeated observations of the same structure may consume the limited token budget at the expense of localized evidence.
We propose \textbf{ClipForest}, a training-free, model-agnostic framework for visual token compression in 3D medical image understanding.
Before visual encoding, ClipForest partitions a volume into clips and merges highly similar slices within each clip, reducing encoder computation without introducing learnable parameters.
After encoding, ClipForest constructs a forest within each clip. Anatomical Continuity Trees capture recurring anatomical structures through local cross-slice correspondences, while a Local Volumetric Tree captures salient regions that emerge later in the clip.
On DeepTumorVQA, Lingshu-7B with ClipForest achieves 103.5\% of its original accuracy while retaining only 5\% of visual tokens and reducing time to first token (TTFT) by 48.0\%.
Extensive experiments across three medical vision--language models and three 3D CT benchmarks demonstrate that ClipForest achieves a state-of-the-art accuracy--latency trade-off at target token retention rates of 5\%, 10\%, and 20\%.

\end{abstract}

\section{Introduction}
\label{sec:intro}

\begin{figure}[t]
  \centering
  \includegraphics[width=\columnwidth]{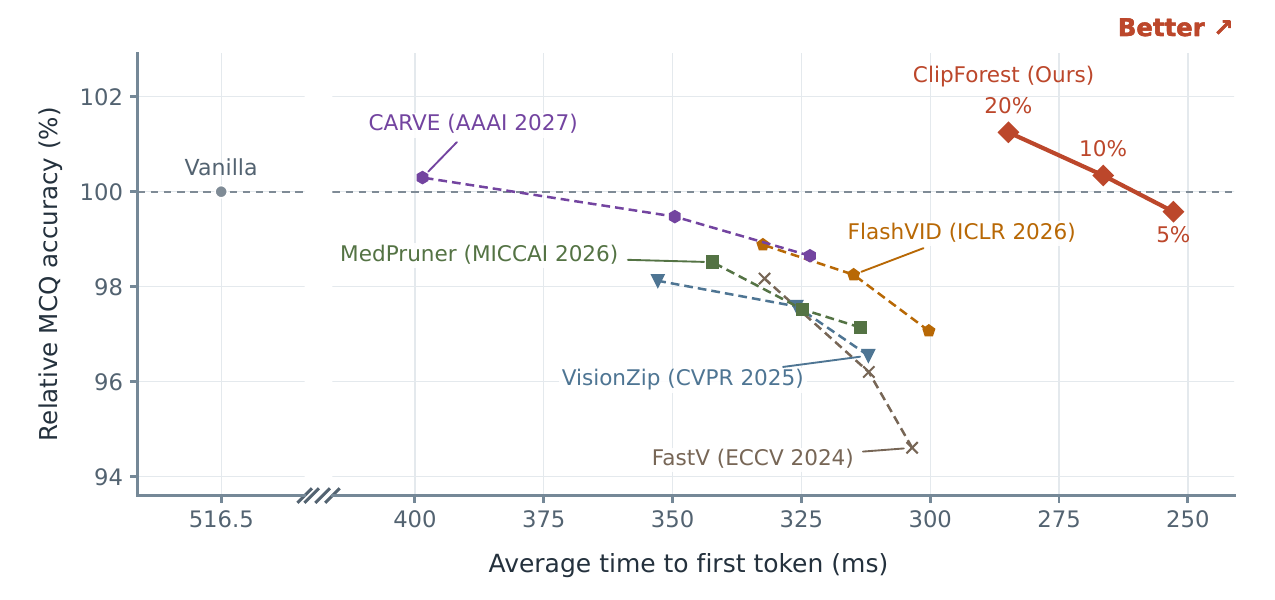}
  \caption{Relative MCQ accuracy and TTFT averaged across three 3D medical benchmarks (AMOS-MM, DeepTumorVQA, and M3D-VQA). \textbf{ClipForest} achieves the highest accuracy and the lowest latency at all three target retention rates (5\%, 10\%, and 20\%).}
  \label{fig:tradeoff}
\end{figure}


Medical vision--language models (VLMs) have advanced 3D medical image understanding, particularly in visual question answering and radiology report generation~\citep{m3d,lingshu,hulumed,clinfusion}.
However, the high spatial resolution and large number of slices in CT volumes impose substantial computational costs on both vision encoding and large language model (LLM) prefill.
The resulting long visual token sequences further exacerbate the compute-bound prefill stage due to the quadratic complexity of dense self-attention.
Anatomical continuity introduces substantial redundancy across adjacent slices, yet subtle inter-slice variations convey essential information about lesion extent and vascular morphology.

Existing approaches to visual token compression in medical VLMs select representative slices or prioritize salient patches~\citep{medpruner,medarc}.
Other methods allocate token budgets across contiguous groups of slices~\citep{volucompose,carve}.
Under aggressive compression, repeated observations of the same anatomical structure may consume the limited token budget at the expense of localized evidence.
This raises a fundamental question.
\emph{Which observations across slices should share a visual token, and which deserve a token of their own?}

\begin{figure}[!t]
  \centering
  \includegraphics[width=\linewidth]{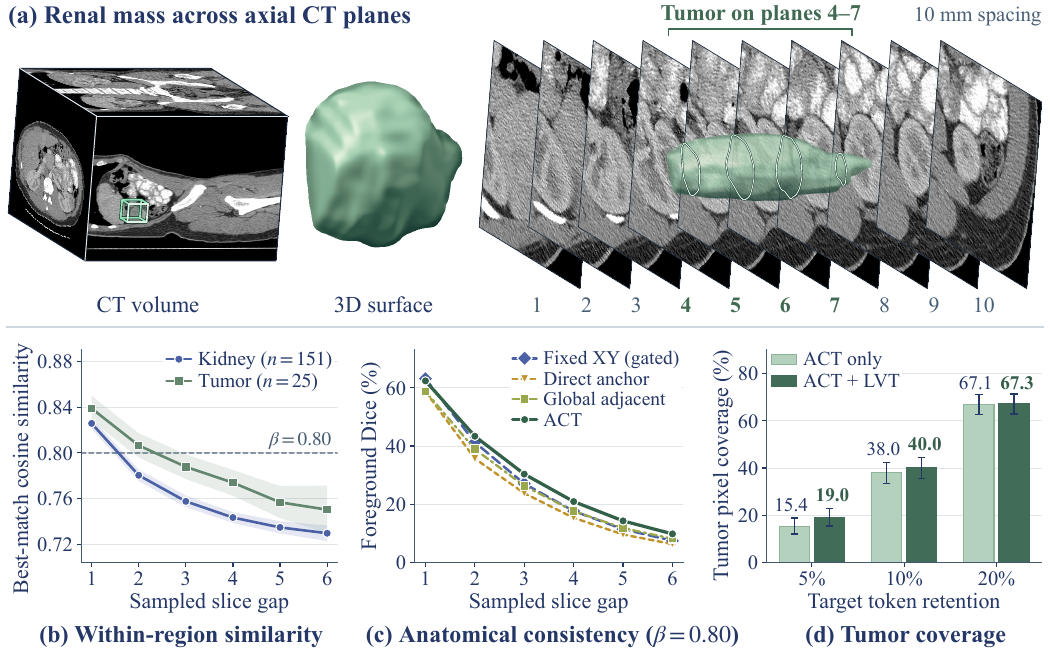}
  \caption{\textbf{Anatomical continuity and local evidence in CT.}
  (a) The annotated renal tumor intersects planes 4--7 of the ten shown. 
  (b) Best-match cosine similarity within the same annotated region decreases with the gap between sampled slices.
  (c) We transfer foreground labels across slices using four matching rules with a common similarity threshold $\beta=0.80$.
  (d) At matched output lengths, adding a Local Volumetric Tree (LVT) to Anatomical Continuity Trees (ACTs) increases the fraction of annotated tumor pixels covered by patches that enter pooling. Shading and error bars show 95\% bootstrap confidence intervals across scans.}
  \label{fig:motivation}
\end{figure}

The renal tumor in \cref{fig:motivation}a illustrates this challenge.
As its cross section changes in shape and size across slices, the same spatial location may correspond to tumor tissue on one slice and surrounding tissue on another.
Matching patches by feature similarity alone also faces a challenge.
On KiTS19~\citep{kits19,kits19challenge}, we observe that even the best feature matches within the same annotated anatomical structure become less similar as the distance between slices increases (\cref{fig:motivation}b).

A key observation is that \textbf{anatomical continuity can persist even as feature similarity decays}.
Although distant views of the same structure may differ substantially, intermediate slices reveal how its appearance and spatial extent evolve gradually.
Our label transfer experiments show that following local correspondences across successive slices preserves anatomical consistency better than direct anchor matching or unrestricted matching between adjacent slices (\cref{fig:motivation}c).
This suggests that patches connected through a sequence of local correspondences can share a single visual token.

Building on this observation, we propose \textbf{ClipForest}, a training-free, model-agnostic framework for visual token compression in 3D medical image understanding.
Before visual encoding, \emph{Continuity-Aware Clip Formation} (CCF) partitions a volume into anatomically coherent clips and merges highly similar slices within each clip, reducing encoder computation without introducing learnable parameters.
After projection, \emph{$k$-Forest} assigns each clip a budget of $k$ visual tokens based on the target retention rate and the number of clips.
Each \emph{Anatomical Continuity Tree} (ACT) starts from the first encoded group and traces a recurring anatomical structure through local correspondences across successive groups.

The same example also illustrates when an anatomical structure needs a token of its own.
The renal tumor in \cref{fig:motivation}a first appears partway through the sequence, leaving no tumor patch on the initial slice from which to trace it.
When a salient region emerges beyond the reach of existing ACTs, ClipForest reallocates one ACT slot to a \emph{Local Volumetric Tree} (LVT) rooted in that region.
The LVT expands within and across neighboring slice groups to capture localized volumetric evidence.
Mass-weighted pooling then aggregates each tree into a single visual token, preserving the per-clip budget.
On KiTS19, this reallocation improves tumor pixel coverage at fixed output length, with the largest gain at 5\% retention (\cref{fig:motivation}d).
Our contributions are threefold.
\begin{itemize}
  \setlength{\itemsep}{2pt}
  \setlength{\parsep}{0pt}
  \setlength{\parskip}{0pt}
  \item We show how the distance between CT slices affects feature matching within annotated structures and identify when local correspondence paths improve anatomical consistency.
  \item We introduce ClipForest, which combines parameter-free clip formation with two complementary tree types under a fixed per-clip budget.
    \item ClipForest achieves the highest average relative MCQ accuracy and the lowest average TTFT among the compression methods compared in \cref{fig:tradeoff} at all three retention rates.
    At 5\% retention, it preserves 99.58\% of Vanilla's accuracy on average while reducing mean TTFT by 51.1\%.
\end{itemize}

\begin{figure*}[!t]
  \centering
  \includegraphics[width=\textwidth]{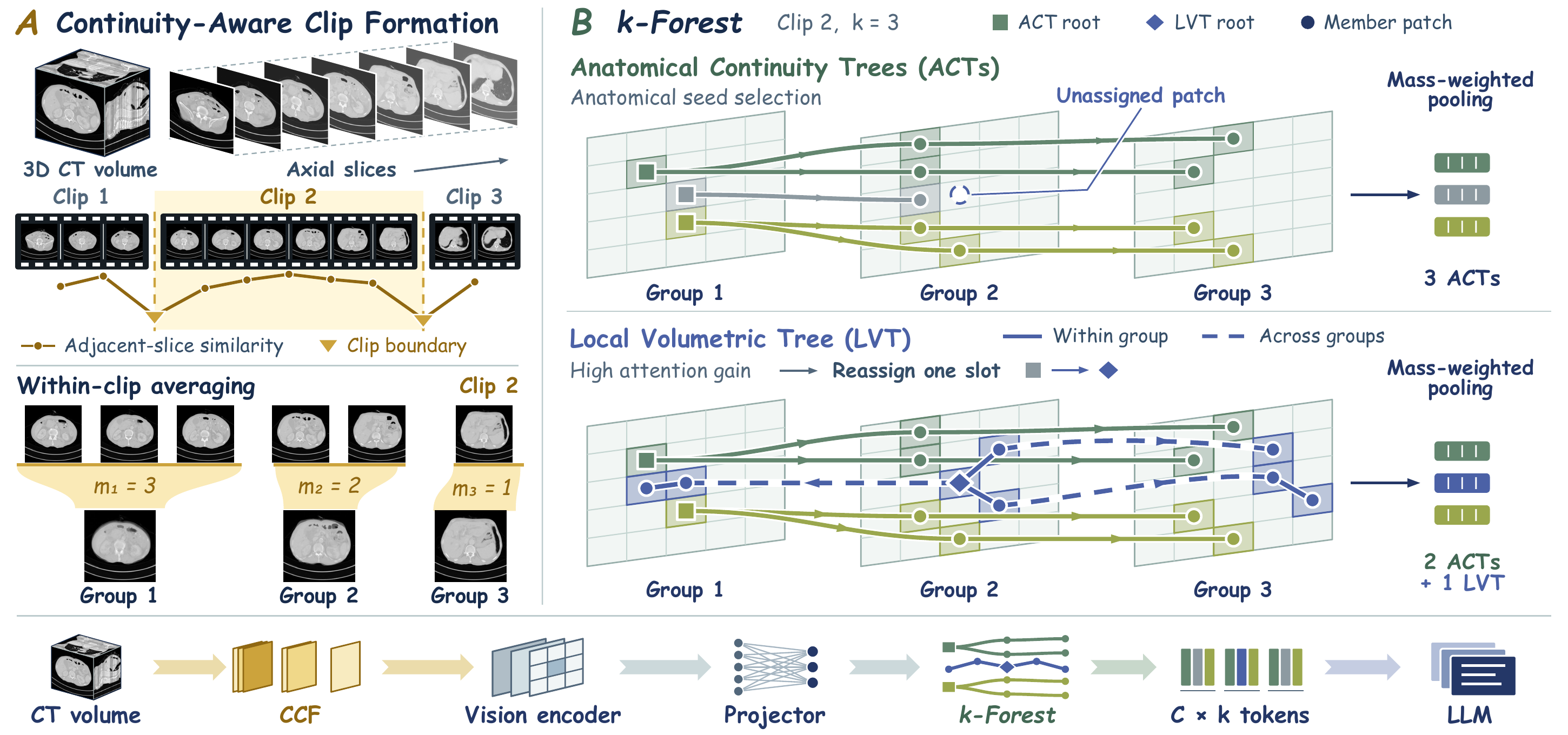}
  \caption{\textbf{Overview of ClipForest.}
  \textbf{(A)} Continuity-Aware Clip Formation (CCF) partitions
  a CT volume into coherent clips and merges similar slices.
  \textbf{(B)} $k$-Forest constructs Anatomical Continuity Trees
  (ACTs) and selectively replaces one ACT with a Local Volumetric
  Tree (LVT, blue) to capture localized evidence while preserving
  the token budget.}
  \label{fig:pipeline}
\end{figure*}

\section{Related Work}
\label{sec:related}

\paragraph{General-purpose visual token compression.}
Visual token compression has been extensively studied for efficient image and video understanding.
Existing approaches reduce visual redundancy through attention-guided selection, diversity-based pruning, and similarity-based merging~\citep{prumerge,divprune,prunevid}.
FastV prunes visual tokens within the language model~\citep{fastv}, while VisionZip selects informative tokens and aggregates contextual features before LLM inference~\citep{visionzip}.
For video understanding, EarlyTom performs frame merging within the vision encoder~\citep{earlytom}, and FlashVID constructs spatiotemporal trees to aggregate redundant tokens across frames~\citep{flashvid}.
While averaging video frames may obscure temporal dynamics, the spatial continuity of medical volumes enables ClipForest to merge highly similar slices before visual encoding.

\paragraph{Visual token compression for 3D medical images.}
Recent methods reduce volumetric redundancy by filtering slices~\citep{medpruner}, selecting salient tokens~\citep{medarc,gtp}, or grouping similar tokens~\citep{medscissor}.
MedPruner combines anchor-based slice filtering with attention-guided token selection~\citep{medpruner}.
MedARC integrates visual attention, textual relevance, and volumetric saliency~\citep{medarc}, while ViToS uses predicted bounding boxes to guide token pruning~\citep{gtp}.
VoluCompose averages spatially aligned features across contiguous slices~\citep{volucompose}, whereas CARVE aggregates tokens around spatial anchors within adaptive windows and separately retrieves localized evidence~\citep{carve}.
ClipForest uses local correspondences across successive slices to follow anatomical structures as their appearance and position change, while reserving capacity for localized evidence under a fixed per-clip token budget.

\section{Method}
\label{sec:method}

Given a CT volume and a target visual token retention rate, \textbf{ClipForest} performs compression in two stages (\cref{fig:pipeline}).
Before visual encoding, \emph{Continuity-Aware Clip Formation} (CCF) partitions the volume into coherent clips and merges highly similar slices within each clip.
After projection, \emph{$k$-Forest} constructs $k$ Anatomical Continuity Trees (ACTs) per clip to capture anatomical continuity through local cross-slice correspondences.
When salient regions emerge beyond the reach of the ACTs, a Local Volumetric Tree (LVT) can replace one ACT to capture localized evidence while preserving the token budget.
Finally, \emph{Mass-Weighted Tree Pooling} aggregates each tree into a single visual token, weighting each patch by the number of original slices it represents.

\subsection{Continuity-Aware Clip Formation}
\label{sec:cutter}

\paragraph{Adaptive clip partitioning.}
Let $x_{1:T}$ denote the ordered, spatially aligned slices after the backbone's native sampling and preprocessing.
We compute $S_{ij}=\cos(\operatorname{vec}x_i,\operatorname{vec}x_j)$ and divide the volume into $C$ clips at interior local minima of the adjacent-slice similarities $b_i=S_{i,i+1}$.
For a flat minimum bounded by higher values, we cut at the middle edge, breaking ties toward the earlier slice.
These boundaries define locally coherent regions for subsequent tree construction.

\paragraph{Within-clip merging.}
Gradual anatomical changes can accumulate across a sequence of similar adjacent slices.
We therefore merge a contiguous interval $I$ only when $S_{ij}>\alpha$ for every distinct pair $i,j\in I$.
Within each clip, we repeatedly select the longest feasible prefix of the remaining slices and record its mean and mass,
\begin{equation}
  \bar{x}_I=\frac{1}{|I|}\sum_{i\in I}x_i,
  \qquad m_I=|I|.
  \label{eq:cutter-mean}
\end{equation}

For fixed clip boundaries, this greedy strategy minimizes the number of representative slices under the pairwise similarity constraint.
Consider an optimal partition of a clip.
Extending its first interval to the longest feasible prefix may absorb entire intervals or shorten the next one, whose remaining portion still satisfies the pairwise constraint.
Repeating this operation on the remaining slices yields the greedy partition without increasing the number of intervals.

For backbones with temporal patch embeddings, we keep the first representative of each clip in a separate group and pack the remaining representatives at the native temporal stride.
We define the mass $m_g$ of each encoded group $g$ as the number of original slices it represents, excluding padding.

\subsection{\texorpdfstring{$k$}{k}-Forest}
\label{sec:forest-budget}

Let $N$ denote the uncompressed visual token count, $r$ the target retention rate, and $P$ the number of projected patches per group.
We distribute the target budget $rN$ equally among the $C$ clips and determine the number of trees per clip as
\begin{equation}
  k=\min\!\left\{P,\max\!\left\{1,
  \left\lfloor rN/C+\tfrac12\right\rfloor
  \right\}\right\}.
  \label{eq:forest-budget}
\end{equation}
Every clip thus contributes at least one visual token.
For $1\leq rN/C\leq P$, the realized retention satisfies $|Ck/N-r|\leq C/(2N)$.

We construct the forests in parallel across clips.
Within each clip, we index encoded groups from $1$ in slice order.
A patch $v=(g,p)$ has in-plane position $p$ and projected feature $z_v$.
We denote the feature similarity between two patches by $s(u,v)=\cos(z_u,z_v)$.

\subsubsection{Anatomical Continuity Trees}
\label{sec:forward-forest}

\paragraph{Anatomical Seed Selection.}
We select salient, visually distinct patches in the first group as starting points for tracing anatomical structures.
Let $A^{(g,h)}_{ij}$ denote the softmax attention from query $i$ to key $j$ in head $h$ of the vision encoder's last global attention block.
For a set of spatial queries $Q$, we aggregate incoming attention at projected position $p$ as
\begin{equation}
  a_g(p;Q)=\frac{1}{H|Q|}
  \sum_{h=1}^{H}\sum_{i\in Q}\sum_{j\in B(p)}
  A^{(g,h)}_{ij},
  \label{eq:patch-attention}
\end{equation}
where $H$ is the number of attention heads and $B(p)$ contains the encoder patches mapped to $p$.

For each patch $v$ in the first group $V_1$, we use all spatial queries to obtain $a(v)=a_1(p;Q_{\mathrm{all}})$.
We initialize the root set $R$ with the most salient patch and progressively add $v^\star$ until $|R|=k$, where
\begin{equation}
  \begin{aligned}
    v^\star &= \arg\max_{v\in V_1\setminus R}
    a(v)\,d(v,R),\\
    d(v,R) &= \min_{u\in R}\bigl(1-s(u,v)\bigr).
  \end{aligned}
  \label{eq:head-roots}
\end{equation}
The distance to the nearest seed discourages redundant roots and promotes coverage of distinct anatomical regions.

\paragraph{Cross-slice correspondence.}
Each root initializes an ACT.
For each subsequent patch $v=(g,p)$, we consider assigned patches in the $3\times3$ neighborhood of $p$ in group $g-1$.
We attach $v$ to the most similar candidate if its similarity is at least $\beta$.
Patches without a qualifying parent remain unassigned.
We evaluate at most $9P$ candidate edges per group transition in parallel and propagate tree assignments in slice order.

Let $\Pi(R,v)$ denote all paths from $R$ to $v$ that advance one group per step and move at most one grid cell along each in-plane axis.
A subsequent patch belongs to an ACT if and only if
\begin{equation}
  \max_{\pi\in\Pi(R,v)}
  \min_{(u,w)\in\pi}s(u,w)\geq\beta,
  \label{eq:act-reachability}
\end{equation}
where $\max\varnothing=-\infty$.
Each assignment extends a path whose edges satisfy the similarity threshold.
Conversely, the predecessor on any such path is assigned by induction, so the most similar available parent also satisfies the threshold.

An ACT can thus follow a structure even as its appearance gradually diverges from the root.
For example, consider three coplanar unit features at angles $0$, $\theta$, and $2\theta$, where $\theta=\arccos\beta$.
Both local similarities equal $\beta$, yet the endpoint similarity is $2\beta^2-1$, only $0.28$ at $\beta=0.8$.

\input{tables/DeepTumorVQA_Token-compression.tex}

\subsubsection{Local Volumetric Tree}
\label{sec:residual-forest}

An anatomical structure may be absent from the first group or overlooked during seed selection.
To capture such regions, we allow one tree to originate from a salient patch beyond the reach of the ACTs.

\paragraph{Local attention gain.}
Let $U$ denote the set of patches left unassigned by the ACTs.
We estimate $\tilde a_g(p)=a_g(p;Q_{\mathrm{probe}})$ using up to four queries at quadrant centers, all attention heads, and all spatial keys.
We use the same probes in every group, including the first, to make the responses comparable.
For $v=(g,p)\in U$ with $g>1$, we measure the normalized attention gain over the first group,
\begin{equation}
  e_v=
  \frac{\bigl[\tilde a_g(p)-
  \max_{q\in\mathcal N(p)}\tilde a_1(q)\bigr]_+}
  {\max\{\epsilon,\max_q\tilde a_1(q)\}},
  \label{eq:attention-excess}
\end{equation}
where $[t]_+=\max(t,0)$ and $\epsilon>0$ ensures numerical stability.
The maximum over the $3\times3$ neighborhood $\mathcal N(p)$ accommodates small spatial shifts in an existing attention response.

\paragraph{Adaptive budget reallocation.}
We form the candidate set
$E=\{v\in U:g(v)>1,\ e_v>\tau\}$.
If $k\geq3$ and $E\neq\varnothing$, we replace the ACT with the lowest product of root saliency and total patch mass,
\begin{equation}
  \mathcal T^-=\arg\min_{\mathcal T}
  a(r_{\mathcal T})\sum_{v\in\mathcal T}m_{g(v)},
  \label{eq:tree-protection}
\end{equation}
where $r_{\mathcal T}$ denotes the root of $\mathcal T$.
To favor evidence distinct from the surviving roots $R^-$, we select the LVT seed by
\begin{equation}
  v_{\mathrm{LVT}}=
  \arg\max_{v\in E}e_v\,d(v,R^-).
  \label{eq:late-seed}
\end{equation}

\paragraph{Volumetric growth.}
The LVT grows from $v_{\mathrm{LVT}}$ by breadth-first search over $U\cup\mathcal T^-$ using 26-neighbor edges with similarity at least $\beta$.
It expands within a group and in both directions along the slice axis, choosing the most similar parent when multiple candidates reach a patch at the same hop.
The other $k-1$ ACTs retain their original members.

\subsubsection{Mass-Weighted Tree Pooling}

Each patch contributes in proportion to the number of original slices represented by its group.
For a fixed tree, the mass-weighted feature reconstruction error admits a unique closed-form minimizer,
\begin{equation}
  \begin{aligned}
    y_{\mathcal T}
    &=\arg\min_y\sum_{v\in\mathcal T}
      m_{g(v)}\|z_v-y\|_2^2\\
    &=\frac{\sum_{v\in\mathcal T}m_{g(v)}z_v}
            {\sum_{v\in\mathcal T}m_{g(v)}}.
  \end{aligned}
  \label{eq:tree-pool}
\end{equation}

In Clip~2 of \cref{fig:pipeline}A, a patch in Group~1 thus receives three times the weight of a patch in Group~3 within the same tree.
We reuse the same assignments and masses across aligned visual streams and order the pooled tokens by their roots' native visual positions.
Replacing one ACT with an LVT preserves the output length of $Ck$ tokens and hence the retention rate $Ck/N$.
Appendix~\ref{app:algorithm} provides the complete algorithm.

\section{Experiments}
\label{sec:experiments}

\input{tables/M3D-VQA.tex}

\subsection{Experimental Setup}

\paragraph{Benchmarks and models.}
We evaluate ClipForest on multiple-choice visual question answering and report generation across three 3D CT benchmarks.
\textbf{DeepTumorVQA 2.0}~\citep{deeptumorvqa} comprises 10,000 multiple-choice questions (MCQs) across 991 CT volumes, covering recognition, measurement, visual reasoning, and medical reasoning.
We evaluate Lingshu-7B~\citep{lingshu} at target token retention rates of 5\%, 10\%, and 20\%.
For \textbf{M3D-VQA}~\citep{m3d}, we use the official 5K test subset, comprising 5,000 MCQs across 1,000 CT volumes covering scan plane, acquisition phase, organ, abnormality, and location.
We evaluate Lingshu-7B and Hulu-Med-7B~\citep{hulumed} at 20\% retention.
On \textbf{AMOS-MM}~\citep{amosmm}, we evaluate Lingshu-7B, Hulu-Med-7B, and ClinFusion-8B~\citep{clinfusion} at 5\% retention using 2,787 MCQs and 400 radiology reports from 400 CT volumes.

\paragraph{Implementation.} 
We adopt the native input preprocessing and slice sampling strategies of each backbone and keep all model weights frozen.
We set $\alpha=0.95$, $\beta=0.80$, and $\tau=0.50$ by default.
The number of trees $k$ is determined automatically according to the target token budget and the number of clips.

\paragraph{Baselines and metrics.}
Vanilla denotes the uncompressed model.
We compare ClipForest with FastV~\citep{fastv}, VisionZip~\citep{visionzip}, FlashVID~\citep{flashvid}, MedPruner~\citep{medpruner}, MedARC~\citep{medarc}, VoluCompose~\citep{volucompose}, and CARVE~\citep{carve}.
On DeepTumorVQA, we additionally adapt GTP~\citep{gtp} to localize candidate regions with the frozen backbone and reuse its visual features.
We configure each baseline to match the target retention rates on each backbone.
We report MCQ accuracy and evaluate report generation using ROUGE-1/L F1~\citep{rouge}, METEOR~\citep{meteor}, and BERTScore recall~\citep{bertscore}, with additional BLEU-1/4~\citep{bleu} scores on M3D-VQA and AMOS-MM.
We measure TTFT from prepared CT inputs to the first generated token and estimate first-token FLOPs on a single NVIDIA RTX 4090 GPU (batch size 1).
Costs include online feature extraction for MedARC and region localization for GTP.

\input{tables/AMOS-MM_Token-compression.tex}

\subsection{Performance and Efficiency across Benchmarks}

\paragraph{DeepTumorVQA.}
As shown in \cref{tab:deeptumorvqa}, ClipForest consistently achieves the highest MCQ accuracy across all three retention rates, outperforming the strongest competing method by 0.45, 0.30, and 0.56 percentage points at 5\%, 10\%, and 20\% retention, respectively.
For report generation, ClipForest ranks first on all four metrics at 5\% and 10\% retention and on three of the four metrics at 20\% retention.
Its advantage becomes particularly pronounced under aggressive compression.
At 5\% retention, ClipForest surpasses CARVE, the strongest baseline for report generation, by 3.33, 1.21, and 2.25 points on ROUGE-1, ROUGE-L, and METEOR, respectively.

ClipForest also achieves the lowest TTFT and first-token FLOPs across all three retention rates.
Compared with the fastest competing method at each retention rate, ClipForest reduces TTFT by 12.0\%--15.3\%.
At 5\% retention, ClipForest improves MCQ accuracy over Vanilla from 37.87\% to 39.20\% while reducing TTFT by 48.0\% and first-token FLOPs by 68.8\%.

\paragraph{M3D-VQA.}
At 20\% target retention, ClipForest achieves the highest MCQ accuracy, the lowest TTFT, and the fewest first-token FLOPs among compression methods on both backbones (\cref{tab:m3d_small}).
It scores 64.62\% on Lingshu-7B and 79.00\% on Hulu-Med-7B, exceeding the best baseline for each model by 0.42 and 0.62 percentage points, respectively.
ClipForest also ranks first among compression methods on ROUGE-1, ROUGE-L, BLEU-1, and BLEU-4 on both models.
On Lingshu-7B, it surpasses Vanilla on all six report generation metrics.
Compared with the fastest baseline on each backbone, ClipForest reduces TTFT by 14.7\% on Lingshu-7B and 12.6\% on Hulu-Med-7B.

\paragraph{AMOS-MM.}
At 5\% target retention, ClipForest achieves the highest MCQ accuracy, lowest TTFT, and fewest first-token FLOPs among compression methods on all three backbones (\cref{tab:amos_mm}).
It also ranks first on all six report generation metrics for Lingshu-7B and ClinFusion-8B.
On ClinFusion-8B, MCQ accuracy ranges from 77.54\% to 78.33\% across compression methods.
The gap is wider for report generation, where ClipForest gains 6.49 points on ROUGE-L and 11.54 points on METEOR over MedPruner, the runner-up on both metrics.
On Hulu-Med-7B, ClipForest outperforms CARVE, the strongest baseline for report generation, by 0.25 percentage points in MCQ accuracy while reducing TTFT by 47.4\% and first-token FLOPs by 49.6\%.

Appendix~\ref{app:deep-mcq} reports MCQ accuracy by question type for all three benchmarks.
\FloatBarrier

\begingroup
\subsection{Ablation Studies}
\setlength{\textfloatsep}{10pt plus 2pt minus 2pt}
\renewcommand{\floatpagefraction}{.8}
\setlength{\dbltextfloatsep}{10pt plus 2pt minus 2pt}
\setlength{\intextsep}{8pt plus 2pt minus 2pt}
\label{sec:ablation}

\paragraph{Component contributions.}
Removing all visual tokens (ZeroVisual) lowers MCQ accuracy from 64.58\% to 43.06\% (\cref{tab:components}).
CCF alone recovers 94.8\% of this gap while reducing model TTFT by 28.5\% relative to Vanilla.

\input{tables/Module-ablation.tex}

Introducing ACTs reduces token retention from 70.06\% to 20.02\% while improving MCQ accuracy from 63.46\% to 64.40\%.
Incorporating LVTs further improves accuracy to 64.62\% at no additional token or FLOP cost.
Overall, ClipForest maintains Vanilla-level accuracy while reducing first-token FLOPs by 62.0\% and model TTFT by 51.5\%.

\begin{figure}[!htbp]
  \centering
  \captionsetup[subfigure]{skip=3pt}
  \begin{subfigure}[t]{.47\columnwidth}
    \centering
    \includegraphics[width=\linewidth]{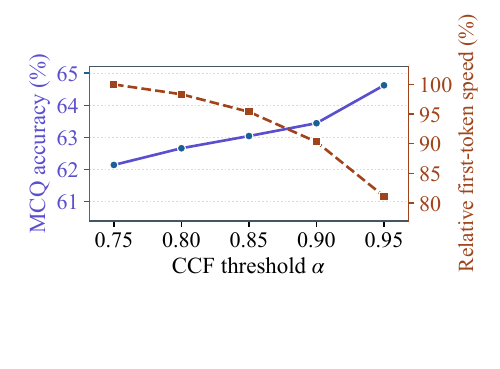}
    \caption{Merge threshold $\alpha$.}
    \label{fig:sens-alpha}
  \end{subfigure}\hfill
  \begin{subfigure}[t]{.47\columnwidth}
    \centering
    \includegraphics[width=\linewidth]{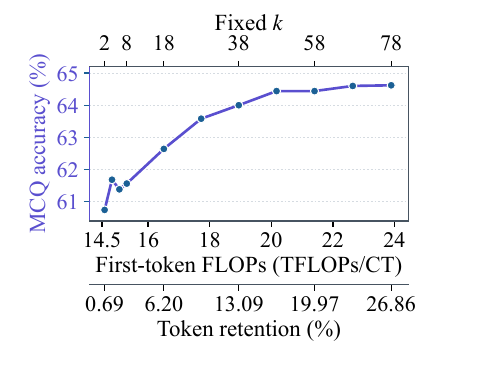}
    \caption{Trees per clip $k$.}
    \label{fig:sens-k}
  \end{subfigure}

  \caption{\textbf{Sensitivity on M3D-VQA with Lingshu-7B.}
  (a) At 20\% target retention, we report first-token speed
  relative to $\alpha=0.75$.
  (b) We fix $k$ across clips and report first-token FLOPs
  per CT.}
  \label{fig:sensitivity}
\end{figure}

The coverage benefit of LVTs becomes more pronounced under aggressive compression.
At 5\% target retention, LVTs incorporate 11.8\% more projected patches at fixed output length and improve MCQ accuracy from 62.16\% to 62.52\%.
On KiTS19, LVTs increase tumor pixel coverage from 15.4\% to 19.0\% at 5\% target retention without introducing additional tokens (\cref{fig:motivation}d).

\paragraph{Efficiency of pre-encoder compression.}
At 20\% target retention, applying CCF before visual encoding reduces encoder input patches by 29.94\%, first-token FLOPs by 16.2\%, and model TTFT by 21.8\% (\cref{tab:placement}).
The two placements differ by only 0.18 percentage points in MCQ accuracy (64.62\% vs.\ 64.80\%).

\begin{figure*}[!t]
  \centering
  \captionsetup{skip=8pt}
  \includegraphics[width=\textwidth]{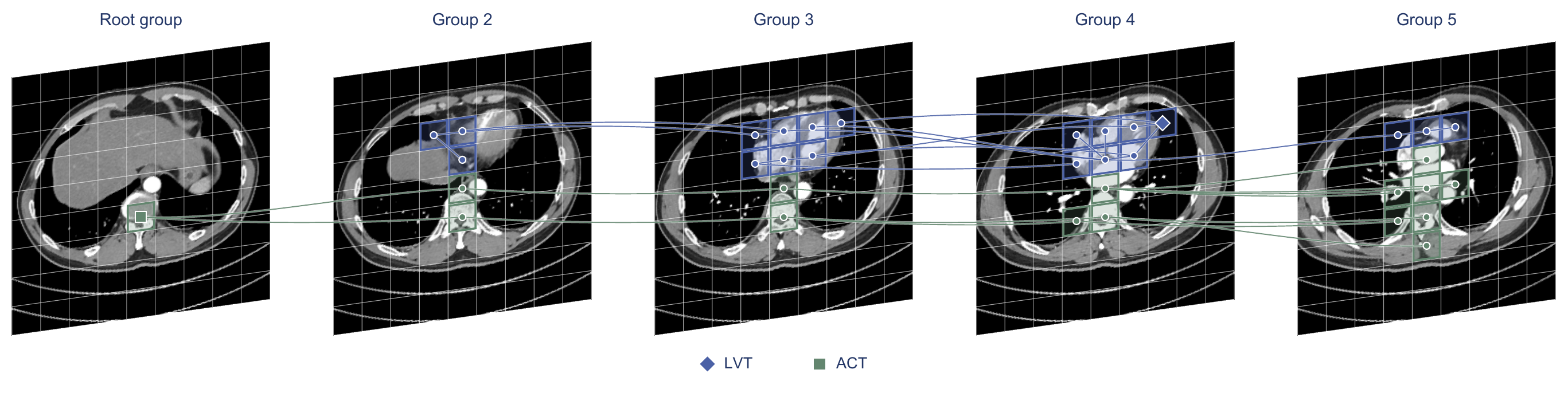}
  \caption{\textbf{Visualization in an AMOS-MM clip.}
  The square marks the ACT root, and the diamond marks the LVT root.}
  \label{fig:trees}
\end{figure*}

\input{tables/Token-selection.tex}

\paragraph{Token selection and pooling strategies.}
At 20\% target retention, ClipForest achieves the highest
MCQ accuracy of 64.62\%, matching the uncompressed model
and outperforming all four alternative strategies
(\cref{tab:token-selection}).
In particular, ClipForest improves accuracy over Attention
Top-$k$ by 2.26 percentage points and surpasses $k$-means
clustering, XY Mean Pooling, and Direct Cosine by 0.90,
0.72, and 0.44 percentage points, respectively.
The pointwise 95\% confidence intervals for all four gains
exclude zero.
These results highlight the benefits of explicitly modeling
cross-slice anatomical continuity and local volumetric
relationships during token aggregation.

\subsection{Sensitivity Analysis}
\label{sec:sensitivity}

Raising $\alpha$ from 0.75 to 0.95 leaves more slices
unmerged, improving MCQ accuracy by 2.48 percentage points
while reducing first-token speed by 18.9\%
(\cref{fig:sens-alpha}).
Increasing $k$ from 38 to 78 more than doubles token
retention (13.09\% to 26.86\%) but improves accuracy by
only 0.62 percentage points (\cref{fig:sens-k}).

\subsection{Visualizing Cross-Slice Correspondences}
\label{sec:visualization}

In \cref{fig:trees}, the ACT links patches along the spine across all five slice groups.
The LVT starts from a salient patch in Group~4 and links patches in the cardiac region across Groups~2--5.
Rooting a tree later in the clip allows ClipForest to capture structures that are absent from the first group or overlooked during initial root selection.
Appendix~\ref{app:trees} shows four more examples.

\section{Conclusion}
\label{sec:conclusion}

We present \textbf{ClipForest}, a training-free, model-agnostic framework for visual token compression in 3D medical image understanding.
ClipForest exploits anatomical continuity across adjacent slices to compress visual information before and after visual encoding.
Anatomical Continuity Trees follow recurring anatomical structures across slices, while Local Volumetric Trees capture localized evidence that emerges later within a clip.
By aggregating each tree into a single token, ClipForest preserves both types of anatomical information under tight token budgets.
The joint reduction in visual encoding and LLM prefill costs substantially accelerates inference over entire CT volumes, reducing end-to-end time to first token by 48.0\% on DeepTumorVQA with Lingshu-7B at 5\% retention.
Extensive experiments across three medical vision--language models and three 3D medical benchmarks demonstrate that ClipForest achieves a state-of-the-art performance--efficiency trade-off at token retention rates ranging from 5\% to 20\%.

\label{sec:main-end}

\par\endgroup

\clearpage


\bibliographystyle{icml2027}
\bibliography{references}

\clearpage
\appendix
\onecolumn
\input{appendix.tex}

\end{document}

%% file: tables/DeepTumorVQA_Token-compression.tex
\begin{table*}[!b]
\centering
\caption{\textbf{DeepTumorVQA results with Lingshu-7B.}
The shaded row shows the uncompressed model. \textbf{Bold} and \underline{underlining} mark the best and second-best results among compression methods at each target retention rate.}
\label{tab:deeptumorvqa}
\scriptsize
\setlength{\tabcolsep}{3.1pt}
\renewcommand{\arraystretch}{1.08}
\newcommand{\cfvenue}[1]{{\tiny\color{black!58}(#1)}}
\resizebox{\textwidth}{!}{%
\begin{tabular}{ll*{7}{c}rr}
\toprule
& & \multicolumn{2}{c}{\textbf{Retention (\%)}}
& \multicolumn{1}{c}{\textbf{MCQ Acc.} $\uparrow$}
& \multicolumn{4}{c}{\textbf{Report Generation} $\uparrow$}
& \multicolumn{2}{c}{\textbf{Efficiency} $\downarrow$} \\
\cmidrule(lr){3-4}\cmidrule(lr){5-5}\cmidrule(lr){6-9}\cmidrule(lr){10-11}
\textbf{Method} & \textbf{Type} & \textbf{Target} & \textbf{Actual}
& \textbf{Overall (\%)} & \textbf{ROUGE-1} & \textbf{ROUGE-L}
& \textbf{METEOR} & \textbf{BERTScore R}
& \shortstack{\textbf{TTFT}\\\textbf{(ms)}} & \shortstack{\textbf{FLOPs}\\\textbf{(T)}} \\
\midrule
\rowcolor{gray!15}
Vanilla & -- & -- & 100.00
  & 37.87 & 29.04 & 17.51 & 17.02 & 87.10 & 545.90 & 55.38 \\
\midrule

\hspace*{1em}FastV \cfvenue{ECCV'24} & Video & \multirow{9}{*}{\textbf{5}} & 5.01
  & 34.82 & 8.70 & 7.42 & 3.09 & 83.71 & 339.66 & 22.70 \\
\hspace*{1em}VisionZip \cfvenue{CVPR'25} & Video &  & 5.01
  & 36.96 & 14.77 & 11.10 & 6.57 & 84.66 & 348.77 & 20.56 \\
\hspace*{1em}FlashVID \cfvenue{ICLR'26} & Video &  & 5.43
  & 37.71 & 13.95 & 10.57 & 5.94 & 84.56 & 337.79 & \underline{19.97} \\
\hspace*{1em}MedPruner \cfvenue{MICCAI'26} & Medical &  & 4.96 
  & 37.32 & 17.95 & 12.91 & 8.47 & 85.23 & 347.21 & 20.69 \\
\hspace*{1em}GTP (adapted) \cfvenue{ICML'26} & Medical &  & 5.01
  & \underline{38.75} & 16.69 & 12.35 & 7.28 & 85.00 & 1013.77 & 63.91 \\
\hspace*{1em}MedARC \cfvenue{arXiv'26} & Medical &  & 5.02
  & 37.60 & 16.67 & 12.47 & 7.36 & 85.17 & 1373.89 & 21.65 \\
\hspace*{1em}VoluCompose \cfvenue{arXiv'26} & Medical &  & 4.49
  & 35.68 & 9.60 & 7.92 & 3.52 & 83.84 & \underline{335.25} & 20.01 \\
\hspace*{1em}CARVE \cfvenue{AAAI'27} & Medical &  & 5.24
  & 38.64 & \underline{18.17} & \underline{12.98} & \underline{8.56} & \underline{85.28} & 363.68 & 20.05 \\
\cmidrule(lr){1-11}
\hspace*{1em}\textbf{ClipForest (Ours)} & Medical &  & 5.00
  & \textbf{39.20} & \textbf{21.50} & \textbf{14.19} & \textbf{10.81} & \textbf{85.71} & \textbf{284.12} & \textbf{17.29} \\
\midrule

\hspace*{1em}FastV \cfvenue{ECCV'24} & Video & \multirow{9}{*}{\textbf{10}} & 9.99
  & 36.17 & 10.74 & 8.96 & 4.11 & 84.05 & \underline{347.29} & 24.30 \\
\hspace*{1em}VisionZip \cfvenue{CVPR'25} & Video &  & 9.99
  & 37.62 & 16.63 & 12.11 & 7.68 & 85.01 & 368.13 & 22.28 \\
\hspace*{1em}FlashVID \cfvenue{ICLR'26} & Video &  & 10.40
  & 38.10 & 18.94 & 13.28 & 8.70 & 85.36 & 347.59 & \underline{21.35} \\
\hspace*{1em}MedPruner \cfvenue{MICCAI'26} & Medical &  & 10.01
  & 37.27 & \underline{20.54} & \underline{13.88} & \underline{10.36} & \underline{85.71} & 356.76 & 22.02 \\
\hspace*{1em}GTP (adapted) \cfvenue{ICML'26} & Medical &  & 9.99
  & 38.80 & 18.19 & 13.13 & 8.34 & 85.27 & 1039.57 & 65.63 \\
\hspace*{1em}MedARC \cfvenue{arXiv'26} & Medical &  & 9.96
  & 36.34 & 19.40 & 13.52 & 9.28 & 85.46 & 1395.77 & 23.36 \\
\hspace*{1em}VoluCompose \cfvenue{arXiv'26} & Medical &  & 9.49
  & 35.69 & 10.73 & 8.91 & 3.97 & 84.04 & 351.35 & 21.74 \\
\hspace*{1em}CARVE \cfvenue{AAAI'27} & Medical &  & 10.13
  & \underline{39.06} & 19.63 & 13.76 & 9.48 & 85.52 & 385.08 & 21.75 \\
\cmidrule(lr){1-11}
\hspace*{1em}\textbf{ClipForest (Ours)} & Medical &  & 10.01
  & \textbf{39.36} & \textbf{23.28} & \textbf{14.87} & \textbf{12.31} & \textbf{86.07} & \textbf{304.41} & \textbf{19.03} \\
\midrule

\hspace*{1em}FastV \cfvenue{ECCV'24} & Video & \multirow{9}{*}{\textbf{20}} & 19.99
  & 37.04 & 15.94 & 12.36 & 6.68 & 84.90 & 368.53 & 27.56 \\
\hspace*{1em}VisionZip \cfvenue{CVPR'25} & Video &  & 19.99
  & 37.50 & 24.13 & 15.66 & 12.30 & 86.15 & 392.01 & 25.79 \\
\hspace*{1em}FlashVID \cfvenue{ICLR'26} & Video &  & 20.29
  & 37.84 & \underline{24.76} & 15.80 & 12.48 & 86.17 & 366.37 & \underline{24.12} \\
\hspace*{1em}MedPruner \cfvenue{MICCAI'26} & Medical &  & 20.02
  & 38.02 & 24.74 & \textbf{16.11} & \underline{12.59} & \underline{86.27} & 389.33 & 25.53 \\
\hspace*{1em}GTP (adapted) \cfvenue{ICML'26} & Medical &  & 19.99
  & 38.77 & 22.75 & 15.14 & 11.88 & 86.04 & 1055.66 & 69.14 \\
\hspace*{1em}MedARC \cfvenue{arXiv'26} & Medical &  & 19.90
  & 36.59 & 21.53 & 14.16 & 11.30 & 85.81 & 1420.48 & 26.85 \\
\hspace*{1em}VoluCompose \cfvenue{arXiv'26} & Medical &  & 19.37
  & 37.49 & 14.67 & 11.03 & 6.11 & 84.66 & \underline{365.37} & 25.20 \\
\hspace*{1em}CARVE \cfvenue{AAAI'27} & Medical &  & 19.41
  & \underline{39.31} & 23.48 & 15.39 & 12.38 & 86.10 & 423.57 & 25.03 \\
\cmidrule(lr){1-11}
\hspace*{1em}\textbf{ClipForest (Ours)} & Medical &  & 19.90
  & \textbf{39.87} & \textbf{25.58} & \underline{15.96} & \textbf{14.40} & \textbf{86.53} & \textbf{321.37} & \textbf{22.50} \\
\bottomrule
\end{tabular}%
}
\end{table*}

%% file: tables/M3D-VQA.tex
\begin{table*}[t]
\centering
\caption{\textbf{M3D-VQA results at 20\% target retention.}
Shaded rows show Vanilla. \textbf{Bold} and \underline{underlining} mark the best and second-best results among compression methods for each backbone.}
\label{tab:m3d_small}
\scriptsize
\setlength{\tabcolsep}{3.6pt}
\renewcommand{\arraystretch}{1.08}
\providecommand{\cfvenue}[1]{{\tiny\color{black!58}(#1)}}
\resizebox{\textwidth}{!}{%
\begin{tabular}{l*{7}{c}rr}
\toprule
& \multicolumn{1}{c}{\textbf{MCQ Acc.} $\uparrow$}
& \multicolumn{6}{c}{\textbf{Report Generation} $\uparrow$}
& \multicolumn{2}{c}{\textbf{Efficiency} $\downarrow$} \\
\cmidrule(lr){2-2}\cmidrule(lr){3-8}\cmidrule(lr){9-10}
\makebox[11.8em][l]{\textbf{Method}} & \textbf{Overall (\%)}
& \textbf{ROUGE-1} & \textbf{ROUGE-L} & \textbf{BLEU-1} & \textbf{BLEU-4}
& \textbf{METEOR} & \textbf{BERTScore R}
& \makebox[3.65em][c]{\shortstack{\textbf{TTFT}\\\textbf{(ms)}}} & \shortstack{\textbf{FLOPs}\\\textbf{(T)}} \\

\midrule
\rowcolor{gray!15}
\textit{Lingshu-7B} / Vanilla
  & 64.58 & 21.24 & 13.87 & 19.99 & 1.53 & 15.83 & 88.69 & 548.01 & 55.28 \\
\hspace*{1em}FastV \cfvenue{ECCV'24}
  & 59.40 & 20.17 & 13.30 & 19.82 & 0.97 & 14.25 & 88.25 & \underline{359.33} & 27.20 \\
\hspace*{1em}VisionZip \cfvenue{CVPR'25}
  & 62.80 & 21.45 & 13.87 & 20.22 & 1.59 & 15.89 & 88.69 & 393.16 & 25.42 \\
\hspace*{1em}FlashVID \cfvenue{ICLR'26}
  & 62.24 & 21.36 & 13.86 & 20.18 & 1.62 & 15.78 & 88.71 & 378.38 & \underline{23.74} \\
\hspace*{1em}MedPruner \cfvenue{MICCAI'26}
  & 62.22 & 21.39 & 13.86 & 19.76 & 1.59 & \textbf{16.12} & \textbf{88.75} & 376.22 & 25.05 \\
\hspace*{1em}MedARC \cfvenue{arXiv'26}
  & \underline{64.20} & 20.85 & 13.77 & 19.94 & 1.52 & 15.08 & 88.60 & 573.83 & 26.43 \\
\hspace*{1em}VoluCompose \cfvenue{arXiv'26}
  & 61.88 & 21.19 & 13.97 & \underline{21.13} & 1.51 & 14.83 & 88.45 & 364.88 & 24.83 \\
\hspace*{1em}CARVE \cfvenue{AAAI'27}
  & 63.32 & \underline{21.87} & \underline{14.19} & 20.98 & \underline{1.78} & 15.75 & 88.67 & 442.59 & 24.65 \\
\cmidrule(lr){1-10}
\hspace*{1em}\textbf{ClipForest (Ours)}
  & \textbf{64.62} & \textbf{22.43} & \textbf{14.50} & \textbf{21.63} & \textbf{1.83} & \underline{16.04} & \underline{88.73} & \textbf{306.68} & \textbf{21.03} \\

\midrule
\rowcolor{gray!15}
\textit{Hulu-Med-7B} / Vanilla
  & 80.56 & 24.47 & 16.05 & 24.81 & 3.24 & 15.85 & 89.39 & 425.86 & 49.72 \\
\hspace*{1em}FastV \cfvenue{ECCV'24}
  & 77.76 & 23.25 & 15.01 & \underline{26.14} & 2.27 & 15.00 & 88.66 & 236.64 & 19.80 \\
\hspace*{1em}VisionZip \cfvenue{CVPR'25}
  & 76.76 & 23.72 & 15.16 & 25.97 & 2.35 & 15.74 & 88.68 & 246.12 & 17.97 \\
\hspace*{1em}FlashVID \cfvenue{ICLR'26}
  & 77.78 & \underline{23.88} & 15.24 & 25.72 & \underline{2.47} & \underline{15.92} & \underline{88.72} & \underline{227.95} & \underline{15.97} \\
\hspace*{1em}MedPruner \cfvenue{MICCAI'26}
  & 76.84 & 23.59 & 15.16 & 26.01 & 2.30 & 15.46 & 88.69 & 233.18 & 17.40 \\
\hspace*{1em}MedARC \cfvenue{arXiv'26}
  & 78.10 & 23.40 & 14.86 & 24.58 & 2.12 & 15.82 & 88.68 & 428.18 & 19.19 \\
\hspace*{1em}VoluCompose \cfvenue{arXiv'26}
  & \underline{78.38} & 23.85 & 15.20 & 25.47 & 2.27 & \textbf{16.08} & \textbf{88.73} & 232.57 & 17.51 \\
\hspace*{1em}CARVE \cfvenue{AAAI'27}
  & 77.98 & 23.81 & \underline{15.32} & 26.03 & \underline{2.47} & 15.11 & 88.56 & 302.76 & 17.47 \\
\cmidrule(lr){1-10}
\hspace*{1em}\textbf{ClipForest (Ours)}
  & \textbf{79.00} & \textbf{24.01} & \textbf{15.63} & \textbf{27.05} & \textbf{2.70} & 15.70 & 88.62 & \textbf{199.35} & \textbf{14.18} \\
\bottomrule
\end{tabular}%
}
\end{table*}

%% file: tables/AMOS-MM_Token-compression.tex
\begin{table*}[t]
\centering
\caption{\textbf{AMOS-MM results at 5\% target retention across three backbones.}
Shaded rows show Vanilla. \textbf{Bold} and \underline{underlining} mark the best and second-best results among compression methods for each backbone.}
\label{tab:amos_mm}
\scriptsize
\setlength{\tabcolsep}{3.6pt}
\renewcommand{\arraystretch}{1.08}
\providecommand{\cfvenue}[1]{{\tiny\color{black!58}(#1)}}
\resizebox{\textwidth}{!}{%
\begin{tabular}{l*{7}{c}rr}
\toprule
& \multicolumn{1}{c}{\textbf{MCQ Acc.} $\uparrow$}
& \multicolumn{6}{c}{\textbf{Report Generation} $\uparrow$}
& \multicolumn{2}{c}{\textbf{Efficiency} $\downarrow$} \\
\cmidrule(lr){2-2}\cmidrule(lr){3-8}\cmidrule(lr){9-10}
\makebox[11.8em][l]{\textbf{Method}} & \textbf{Overall (\%)}
& \textbf{ROUGE-1} & \textbf{ROUGE-L} & \textbf{BLEU-1} & \textbf{BLEU-4}
& \textbf{METEOR} & \textbf{BERTScore R}
& \makebox[3.65em][c]{\shortstack{\textbf{TTFT}\\\textbf{(ms)}}} & \shortstack{\textbf{FLOPs}\\\textbf{(T)}} \\

\midrule
\rowcolor{gray!15}
\textit{ClinFusion-8B} / Vanilla
  & 81.49 & 49.57 & 29.87 & 45.29 & 14.89 & 32.81 & 92.11 & 218.08 & 20.98 \\
\hspace*{1em}MedPruner \cfvenue{MICCAI'26}
  & 77.54 & \underline{35.28} & \underline{21.41} & 28.00 & 5.07 & \underline{18.45} & \underline{89.85} & 185.99 & 17.51 \\
\hspace*{1em}VisionZip \cfvenue{CVPR'25}
  & \underline{77.97} & 31.30 & 19.70 & 21.50 & 2.18 & 14.75 & 88.53 & \underline{185.61} & 17.47 \\
\hspace*{1em}FlashVID \cfvenue{ICLR'26}
  & 77.79 & 32.24 & 20.36 & \underline{29.45} & \underline{6.05} & 17.70 & 89.56 & 186.09 & \underline{17.41} \\
\hspace*{1em}CARVE \cfvenue{AAAI'27}
  & 77.86 & 32.18 & 20.13 & 23.46 & 3.20 & 15.74 & 89.00 & 190.70 & 17.43 \\
\cmidrule(lr){1-10}
\hspace*{1em}\textbf{ClipForest (Ours)}
  & \textbf{78.33} & \textbf{44.86} & \textbf{27.90} & \textbf{39.21} & \textbf{12.95} & \textbf{29.99} & \textbf{91.33} & \textbf{184.26} & \textbf{16.94} \\

\midrule
\rowcolor{gray!15}
\textit{Lingshu-7B} / Vanilla
  & 61.39 & 35.62 & 20.37 & 35.60 & 6.38 & 19.39 & 90.21 & 577.74 & 59.73 \\
\hspace*{1em}MedPruner \cfvenue{MICCAI'26}
  & 61.50 & 22.66 & 14.80 & \underline{20.18} & 2.70 & \underline{10.57} & \underline{88.32} & 383.92 & 24.16 \\
\hspace*{1em}VisionZip \cfvenue{CVPR'25}
  & \underline{61.72} & 17.14 & 12.47 & 12.94 & 1.99 & 6.72 & 87.53 & 373.49 & 24.04 \\
\hspace*{1em}FlashVID \cfvenue{ICLR'26}
  & 61.54 & 14.90 & 11.11 & 10.85 & 1.44 & 5.67 & 87.41 & \underline{362.07} & \underline{23.32} \\
\hspace*{1em}CARVE \cfvenue{AAAI'27}
  & 61.39 & \underline{22.71} & \underline{14.90} & 19.24 & \underline{2.90} & 10.33 & \underline{88.32} & 381.67 & 23.53 \\
\cmidrule(lr){1-10}
\hspace*{1em}\textbf{ClipForest (Ours)}
  & \textbf{61.75} & \textbf{28.27} & \textbf{17.49} & \textbf{24.93} & \textbf{4.02} & \textbf{13.57} & \textbf{89.10} & \textbf{312.36} & \textbf{20.52} \\

\midrule
\rowcolor{gray!15}
\textit{Hulu-Med-7B} / Vanilla
  & 70.15 & 30.20 & 19.07 & 25.66 & 4.67 & 15.53 & 89.65 & 1908.37 & 242.18 \\
\hspace*{1em}MedPruner \cfvenue{MICCAI'26}
  & 67.20 & \underline{27.59} & 17.30 & \underline{19.04} & \underline{3.24} & \underline{13.86} & \underline{89.35} & 865.18 & 50.60 \\
\hspace*{1em}VisionZip \cfvenue{CVPR'25}
  & 66.59 & 24.88 & 16.16 & 15.51 & 2.52 & 11.80 & 88.86 & 1551.83 & 55.15 \\
\hspace*{1em}FlashVID \cfvenue{ICLR'26}
  & 66.95 & 24.63 & 16.39 & 13.38 & 2.20 & 11.18 & 88.77 & \underline{793.41} & \underline{48.63} \\
\hspace*{1em}CARVE \cfvenue{AAAI'27}
  & \underline{67.28} & \textbf{29.46} & \textbf{18.68} & \textbf{21.77} & \textbf{3.93} & \textbf{14.75} & \textbf{89.48} & 911.66 & 50.38 \\
\cmidrule(lr){1-10}
\hspace*{1em}\textbf{ClipForest (Ours)}
  & \textbf{67.53} & 27.23 & \underline{17.83} & 18.87 & 3.08 & 13.18 & 89.18 & \textbf{479.23} & \textbf{25.40} \\
\bottomrule
\end{tabular}%
}
\end{table*}

%% file: tables/Module-ablation.tex
\begin{table}[!htbp]
  \centering
  \caption{\textbf{ClipForest ablations on M3D-VQA with Lingshu-7B.}}
  \label{tab:ablation}

  \newcommand{\modon}{\textcolor[RGB]{14,126,60}{\(\checkmark\)}}
  \newcommand{\modoff}{\textcolor[RGB]{182,41,42}{\(\times\)}}

  \captionsetup[subtable]{font=footnotesize,position=top,skip=3pt}
  \scriptsize
  \setlength{\tabcolsep}{1pt}
  \renewcommand{\arraystretch}{1.10}

  \begin{subtable}{\columnwidth}
    \centering
    \caption{CCF and $k$-Forest at 20\% and 5\% target retention.}
    \label{tab:components}

    \begin{tabular*}{\linewidth}
    {@{\extracolsep{\fill}}*{7}{c}@{}}
      \toprule

      \multirow{2}{*}{CCF}
      & \multicolumn{2}{c}{$k$-Forest}
      & \multirow{2}{*}{\shortstack{Retention\\(\%)$\downarrow$}}
      & \multirow{2}{*}{\shortstack{MCQ Acc.\\(\%)$\uparrow$}}
      & \multirow{2}{*}{\shortstack{FLOPs\\(T)$\downarrow$}}
      & \multirow{2}{*}{\shortstack{Model TTFT\\(ms)$\downarrow$}} \\

      \cmidrule(lr){2-3}

      & ACT & LVT & & & & \\

      \midrule

      \multicolumn{3}{c}{\textit{Vanilla}}
      & 100.00 & 64.58 & 55.28 & 478 \\

      \multicolumn{3}{c}{\textit{ZeroVisual}}
      & 0.00 & 43.06 & 0.87 & 26 \\

      \midrule

      \modon & \modoff & \modoff
      & 70.06 & 63.46 & 39.62 & 342 \\

      \midrule

      \modon & \modon & \modoff
      & 20.02 & 64.40 & 21.03 & 229 \\

      \modon & \modon & \modon
      & 20.02 & \textbf{64.62}
      & 21.03 & 232 \\

      \midrule

      \modon & \modon & \modoff
      & 5.02 & 62.16 & 15.74 & 190 \\

      \modon & \modon & \modon
      & 5.02 & \textbf{62.52} & 15.74 & 194 \\

      \bottomrule
    \end{tabular*}
  \end{subtable}

  \par\medskip

  \begin{subtable}{\columnwidth}
    \centering
    \caption{CCF placement at 20\% target retention.}
    \label{tab:placement}

    \begin{tabular*}{\linewidth}
    {@{\extracolsep{\fill}}lccccc@{}}
      \toprule

      Position
      & \shortstack{Retention\\(\%)}
      & \shortstack{Encoder\\patches (\%)}
      & \shortstack{MCQ Acc.\\(\%)$\uparrow$}
      & \shortstack{FLOPs\\(T)$\downarrow$}
      & \shortstack{Model TTFT\\(ms)$\downarrow$} \\

      \midrule

      Before encoder
      & 20.02 & 70.06 & 64.62 & 21.03 & 232 \\

      After encoder
      & 20.09 & 100.00 & 64.80 & 25.09 & 297 \\

      \bottomrule
    \end{tabular*}
  \end{subtable}
\end{table}

%% file: tables/Token-selection.tex
\begin{table}[!htbp]
  \centering
  \caption{\textbf{Token selection and pooling on M3D-VQA with Lingshu-7B.}
  $\Delta$ is the MCQ accuracy gain of ClipForest over each baseline in percentage points.
  The reported pointwise 95\% CIs use 5,000 paired CT-level bootstrap resamples.}
  \label{tab:token-selection}
  \footnotesize
  \setlength{\tabcolsep}{1.5pt}
  \renewcommand{\arraystretch}{1.08}
  \begin{tabular*}{\columnwidth}{@{\extracolsep{\fill}}lccc@{}}
    \toprule
    Method & MCQ Acc. (\%)$\uparrow$ & $\Delta$ (pp) & 95\% CI \\
    \midrule
    Vanilla & 64.58 & --- & --- \\
    \midrule
    Attention Top-$k$ & 62.36 & $+2.26$ & $[1.50, 3.02]$ \\
    $k$-means         & 63.72 & $+0.90$ & $[0.28, 1.52]$ \\
    XY Mean Pooling   & 63.90 & $+0.72$ & $[0.14, 1.32]$ \\
    Direct Cosine     & 64.18 & $+0.44$ & $[0.02, 0.88]$ \\
    \midrule
    \textbf{ClipForest (Ours)} & \textbf{64.62} & --- & --- \\
    \bottomrule
  \end{tabular*}
\end{table}

%% file: appendix.tex
\section{ClipForest Pseudocode}
\label{app:algorithm}

Algorithm~\ref{alg:clipforest} processes one volume at a time. Each clip receives the same budget of $k$ roots.
When a salient region has no path to a first-group root, the algorithm can reassign one of these roots to a later group.
The resulting forest still produces exactly $k$ tokens per clip.

\begin{algorithm}[!htbp]
\caption{ClipForest for a single CT volume}
\label{alg:clipforest}
\small
\renewcommand{\algorithmicrequire}{\textbf{Input}}
\renewcommand{\algorithmicensure}{\textbf{Output}}
\begin{algorithmic}[1]
\REQUIRE Ordered slices $x_{1:T}$, native token count $N$, projected grid size $P$ per group, target retention $r$, and thresholds $\alpha,\beta,\tau$.
\ENSURE A sequence of $Ck$ visual tokens.
\STATE \textbf{Continuity-Aware Clip Formation}
\STATE Compute $S_{ij}\gets\cos(\operatorname{vec}x_i,\operatorname{vec}x_j)$ for all slice pairs.
\STATE Split at interior minima of $S_{i,i+1}$ to obtain $C$ clips. Cut flat minima at the middle edge, breaking ties to the left.
\FORALL{clips $c$}
  \WHILE{unprocessed slices remain in $c$}
    \STATE Take the longest remaining prefix $I$ with $S_{ij}>\alpha$ for every distinct $i,j\in I$.
    \STATE Replace $I$ by its mean slice with mass $|I|$ and advance past $I$.
  \ENDWHILE
  \STATE Pack the means at the native temporal stride, keeping the first mean in its own group $h_c$.
  \STATE Set each group mass $m_g$ to the sum of its constituent masses, excluding padding.
\ENDFOR
\STATE \textbf{$k$-Forest}
\STATE $k\gets\min\{P,\max\{1,\lfloor rN/C+1/2\rfloor\}\}$.
\STATE Encode and project the groups to obtain features $z_v$. Collect full incoming attention $a$ on the first group of each clip.
\STATE If $k\geq 3$ and any clip has multiple groups, estimate attention $\tilde a$ using up to four quadrant-center queries per group.
\STATE Let $s(u,v)=\cos(z_u,z_v)$ and $d(v,R)=\min_{u\in R}(1-s(u,v))$.
\FORALL{clips $c$ in parallel}
  \STATE $H\gets$ patches in $h_c$ and $R\gets\{\arg\max_{v\in H}a(v)\}$.
  \WHILE{$|R|<k$}
    \STATE $R\gets R\cup\{\arg\max_{v\in H\setminus R}a(v)d(v,R)\}$.
  \ENDWHILE
  \STATE Initialize one Anatomical Continuity Tree (ACT) at each root in $R$.
  \FOR{each group $g$ after $h_c$ in slice order}
    \STATE For each patch $v$ in $g$, find assigned patches $u$ in its $3\times3$ neighborhood in $g-1$ with $s(u,v)\geq\beta$.
    \STATE If any qualify, attach $v$ to the one with highest $s(u,v)$ and inherit its ACT.
  \ENDFOR
  \IF{$k\geq 3$ and $c$ has multiple groups}
    \STATE $U\gets$ all unassigned patches in $c$, including those in $h_c$.
    \STATE $b_p\gets\max_{q\in\mathcal N(p)}\tilde a_{h_c}(q)$ at each position $p$, where $\mathcal N(p)$ is its $3\times3$ neighborhood.
    \STATE $A\gets\max\{\epsilon,\max_q\tilde a_{h_c}(q)\}$, where $\epsilon>0$ prevents division by zero.
    \STATE $e_v\gets[\tilde a_g(p)-b_p]_+/A$ for each $v=(g,p)\in U$ with $g>h_c$.
    \STATE $E\gets\{v\in U:g(v)>h_c,\ e_v>\tau\}$.
    \IF{$E\neq\varnothing$}
      \STATE Retire the ACT $\mathcal T$ minimizing $a(r_{\mathcal T})\sum_{v\in\mathcal T}m_{g(v)}$ and remove its root $r_{\mathcal T}$ from $R$.
      \STATE $v^\star\gets\arg\max_{v\in E} e_v d(v,R)$.
      \STATE Grow one Local Volumetric Tree (LVT) from $v^\star$ by breadth-first search on $U\cup\mathcal T$.
      \STATE Use 26-neighbor edges with $s(u,v)\geq\beta$. At each hop, choose the most similar eligible parent.
    \ENDIF
  \ENDIF
  \STATE For each final tree $\mathcal T$, compute $y_{\mathcal T}\gets\dfrac{\sum_{v\in\mathcal T}m_{g(v)}z_v}{\sum_{v\in\mathcal T}m_{g(v)}}$.
\ENDFOR
\RETURN All pooled tokens $y_{\mathcal T}$ in root position order.
\end{algorithmic}
\end{algorithm}

\clearpage
\section{MCQ Accuracy by Question Type}
\label{app:deep-mcq}

\Cref{tab:deep-mcq,tab:m3d-mcq,tab:amos-mcq} break down the results of \cref{tab:deeptumorvqa,tab:m3d_small,tab:amos_mm} by question type.
Counts in parentheses give the number of questions. We compute overall accuracy by dividing the total number of correct answers by the total number of questions.
For each backbone and target retention rate, bold and underlined scores identify the best and second-best compression methods, including ties. Gray rows show the uncompressed models.

\input{tables/DeepTumorVQA-MCQ.tex}

\paragraph{DeepTumorVQA.}
At 5\% retention, ClipForest answers 620 of 1,905 medical reasoning questions correctly, compared with 504 for Vanilla.
ClipForest achieves the highest medical reasoning accuracy among compression methods at all three retention rates.

\paragraph{M3D-VQA and AMOS-MM.}
On M3D-VQA, ClipForest ranks first among compression methods on abnormality questions with both Lingshu-7B and Hulu-Med-7B.
On AMOS-MM, it achieves the highest accuracy on therapeutic suggestions with Lingshu-7B and ClinFusion-8B, and on risk evaluation with Hulu-Med-7B.

\clearpage
\input{tables/M3D-VQA-MCQ.tex}
\input{tables/AMOS-MM-MCQ.tex}

\clearpage
\section{Cost of Constructing the Visual Sequence}
\label{sec:profile}

\begin{figure}[!htbp]
  \centering
  \includegraphics[width=.94\linewidth]{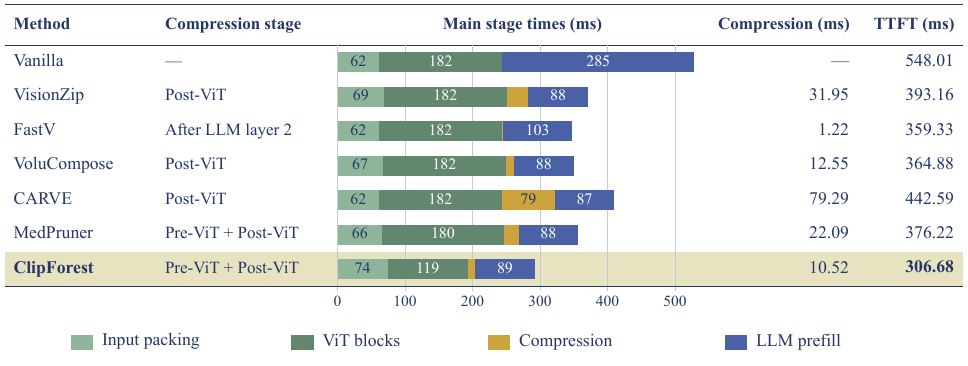}
  \caption{\textbf{Time to first token on M3D-VQA with Lingshu-7B at 20\% target retention.}
  Bars show mean stage times over 1,000 CT scans. We measure end-to-end TTFT separately with profiling disabled on the same scan--question pairs.}
  \label{fig:stage-profile}
\end{figure}

\paragraph{Where does ClipForest save time?}
As shown in \cref{fig:stage-profile}, LLM prefill takes 87--89\,ms for CARVE, MedPruner, and ClipForest.
The largest differences arise before prefill.
By merging similar slices before encoding, ClipForest reduces the time spent in the vision transformer blocks to 119\,ms, compared with 182\,ms for CARVE and 180\,ms for MedPruner.
Compression itself takes 10.52\,ms for ClipForest, compared with 79.29\,ms for CARVE and 22.09\,ms for MedPruner.
Overall, ClipForest achieves the lowest end-to-end TTFT at 306.68\,ms, a 44.0\% reduction relative to Vanilla and a 14.7\% reduction relative to FastV, the fastest baseline.

\clearpage
\section{Additional Tree Visualizations}
\label{app:trees}

\begin{figure}[!htbp]
  \centering
  \begin{subfigure}{.856\linewidth}
    \centering
    \includegraphics[width=\linewidth]{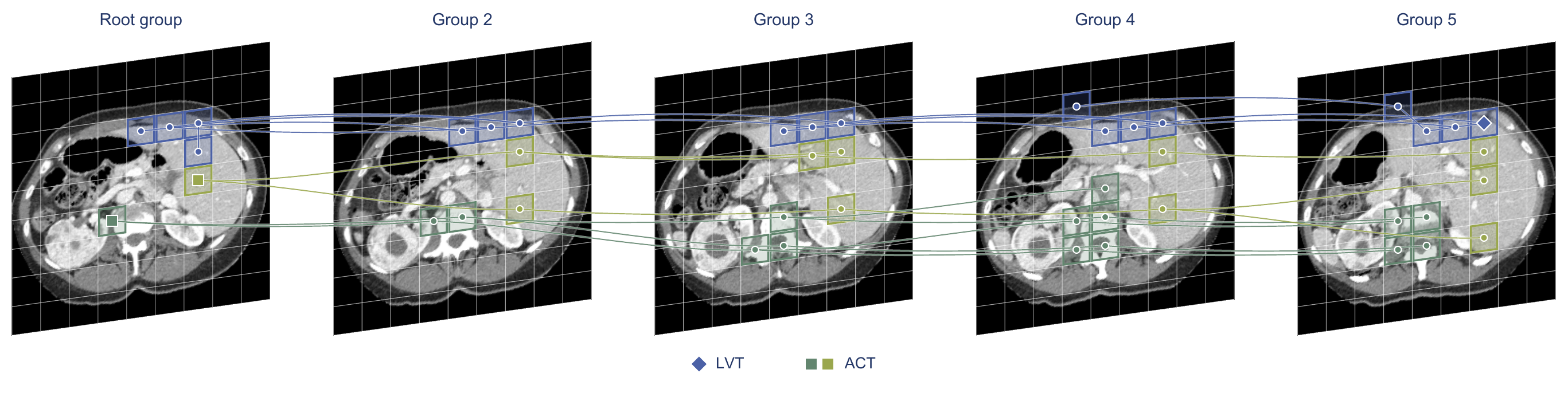}
    \caption{DeepTumorVQA, axial view. The LVT is rooted in Group~5.}
  \end{subfigure}\par
  \begin{subfigure}{.856\linewidth}
    \centering
    \includegraphics[width=\linewidth]{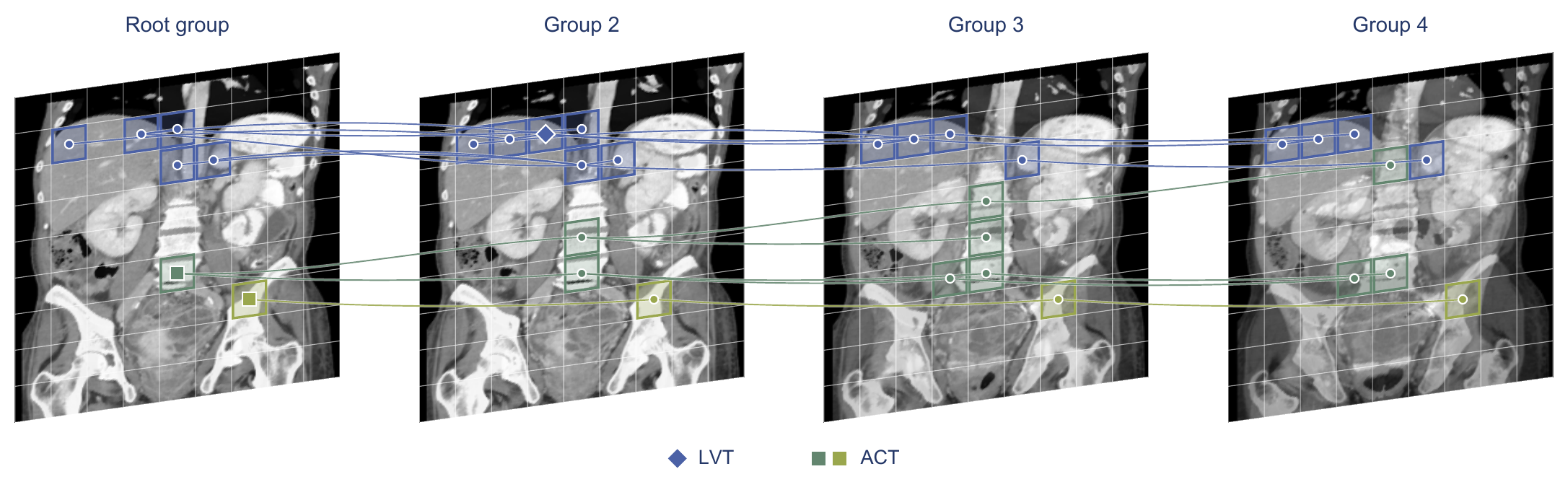}
    \caption{M3D-VQA, coronal view. The LVT is rooted in Group~2.}
  \end{subfigure}\par
  \begin{subfigure}{.856\linewidth}
    \centering
    \includegraphics[width=\linewidth]{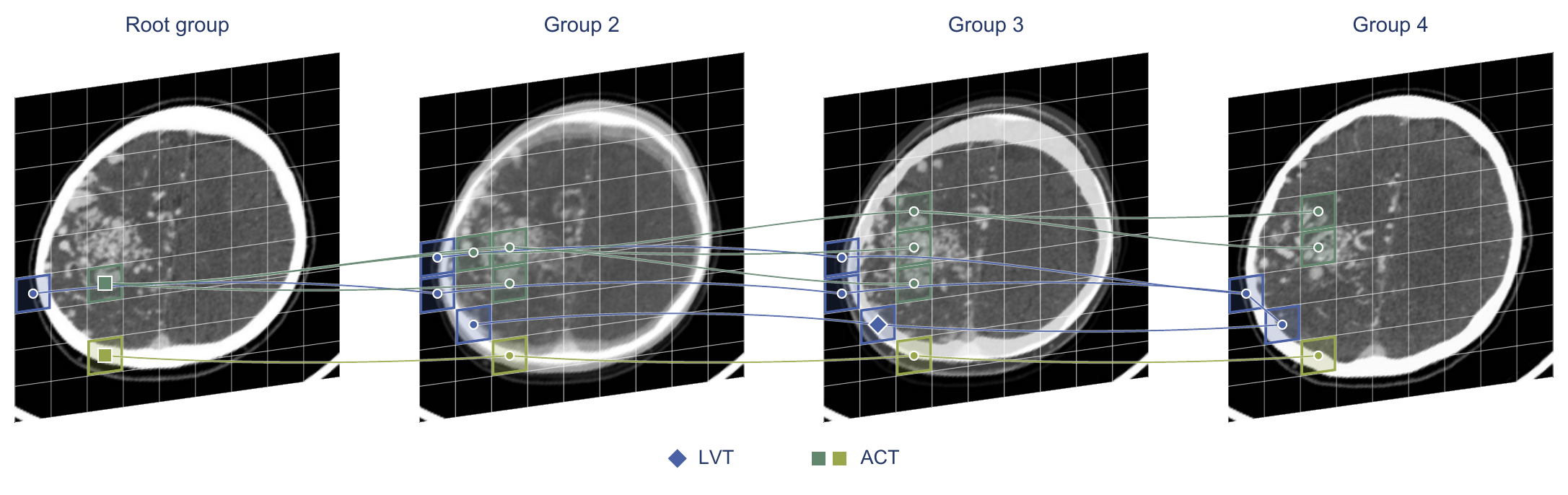}
    \caption{M3D-VQA, axial view. The LVT is rooted in Group~3.}
  \end{subfigure}\par
  \begin{subfigure}{.856\linewidth}
    \centering
    \includegraphics[width=\linewidth]{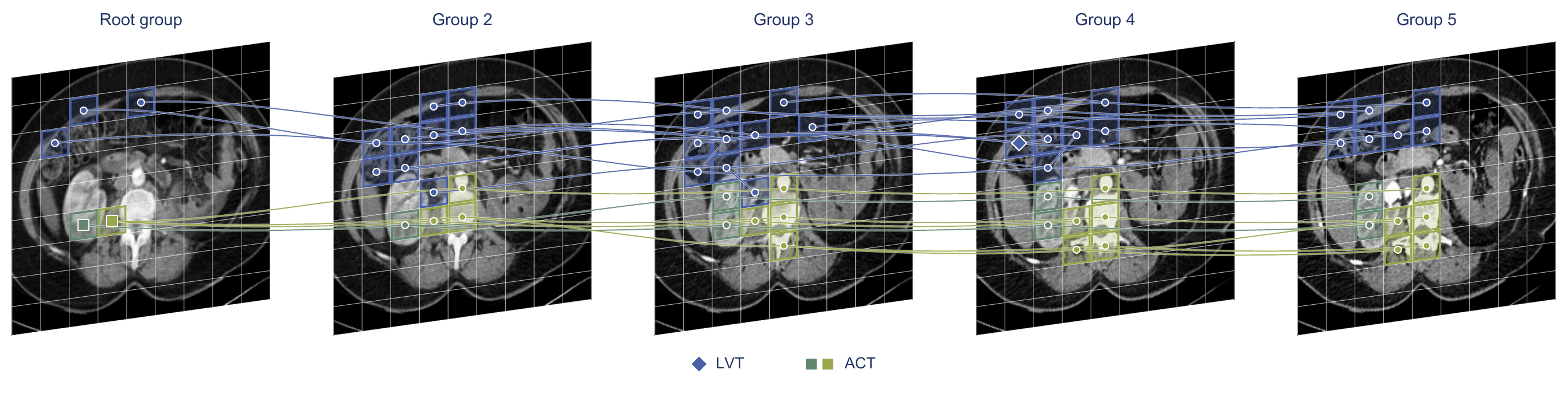}
    \caption{M3D-VQA, axial view. The LVT is rooted in Group~4.}
  \end{subfigure}\par
  \caption{\textbf{Cross-slice correspondences in four additional clips.}
  Each panel shows two selected ACTs and one LVT from a single clip.
  Squares mark ACT roots, diamonds mark LVT roots, and circles denote
  other patches in each tree. Lines connect each non-root patch to its parent.}
  \label{fig:extra-trees}
\end{figure}

\Cref{fig:extra-trees} shows how the two tree types span a clip(k=3). The ACTs start in the first group.
The LVT can start in any later group and expand in either direction along the slice axis.
In panel~(a), for example, the LVT starts in the last group and reaches back to the first.

%% file: tables/DeepTumorVQA-MCQ.tex
\begin{table}[!htbp]
\centering
\caption{\textbf{MCQ accuracy (\%) by question type on DeepTumorVQA with Lingshu-7B.}
Each block uses the same target retention as its counterpart in \cref{tab:deeptumorvqa}.}
\label{tab:deep-mcq}
\small
\renewcommand{\arraystretch}{1.10}
\setlength{\tabcolsep}{9.5pt}
\resizebox{\linewidth}{!}{%
\begin{tabular}{cl*{5}{c}}
\toprule
\shortstack{\textbf{Target}\\\textbf{retention}} & \textbf{Method}
& \shortstack{\textbf{Recognition}\\(2,023)}
& \shortstack{\textbf{Measurement}\\(2,023)}
& \shortstack{\textbf{Visual}\\\textbf{reasoning}\\(4,049)}
& \shortstack{\textbf{Medical}\\\textbf{reasoning}\\(1,905)}
& \shortstack{\textbf{Overall}\\(10,000)} \\
\midrule
\rowcolor{gray!15}
-- & Vanilla & 54.08 & 31.39 & 38.38 & 26.46 & 37.87 \\
\midrule
\multirow{9}{*}{5\%} & \hspace*{1em}FastV & 49.38 & 31.39 & 34.58 & 23.52 & 34.82 \\
 & \hspace*{1em}VisionZip & 50.72 & \underline{33.02} & 36.85 & 26.77 & 36.96 \\
 & \hspace*{1em}FlashVID & 50.87 & \underline{33.02} & 37.02 & 30.18 & 37.71 \\
 & \hspace*{1em}MedPruner & 51.66 & 31.98 & 36.38 & 29.76 & 37.32 \\
 & \hspace*{1em}GTP (adapted) & \textbf{53.73} & 32.82 & \underline{37.94} & \underline{30.87} & \underline{38.75} \\
 & \hspace*{1em}MedARC & 52.05 & 32.23 & 36.87 & 29.50 & 37.60 \\
 & \hspace*{1em}VoluCompose & 50.27 & \underline{33.02} & 35.76 & 22.83 & 35.68 \\
 & \hspace*{1em}CARVE & 52.99 & \textbf{33.22} & 37.84 & \underline{30.87} & 38.64 \\
\cmidrule(lr){2-7}
 & \hspace*{1em}\textbf{ClipForest (Ours)} & \underline{53.39} & 32.87 & \textbf{38.40} & \textbf{32.55} & \textbf{39.20} \\
\midrule
\multirow{9}{*}{10\%} & \hspace*{1em}FastV & 50.12 & 32.33 & 36.33 & 25.09 & 36.17 \\
 & \hspace*{1em}VisionZip & 51.56 & \textbf{33.12} & 37.64 & 27.56 & 37.62 \\
 & \hspace*{1em}FlashVID & 51.90 & 31.88 & 37.59 & \underline{31.13} & 38.10 \\
 & \hspace*{1em}MedPruner & 51.71 & 31.09 & 37.10 & 28.87 & 37.27 \\
 & \hspace*{1em}GTP (adapted) & \underline{53.98} & 32.87 & 38.48 & 29.66 & 38.80 \\
 & \hspace*{1em}MedARC & 51.85 & 31.09 & 36.13 & 25.88 & 36.34 \\
 & \hspace*{1em}VoluCompose & 50.02 & 32.67 & 35.79 & 23.46 & 35.69 \\
 & \hspace*{1em}CARVE & 53.68 & \underline{32.92} & \textbf{38.90} & 30.39 & \underline{39.06} \\
\cmidrule(lr){2-7}
 & \hspace*{1em}\textbf{ClipForest (Ours)} & \textbf{54.52} & 31.59 & \underline{38.75} & \textbf{32.81} & \textbf{39.36} \\
\midrule
\multirow{9}{*}{20\%} & \hspace*{1em}FastV & 51.56 & 32.82 & 37.27 & 25.62 & 37.04 \\
 & \hspace*{1em}VisionZip & 51.90 & 32.03 & 37.42 & 28.19 & 37.50 \\
 & \hspace*{1em}FlashVID & 51.90 & 31.44 & 37.61 & 30.18 & 37.84 \\
 & \hspace*{1em}MedPruner & 52.00 & 32.72 & 38.21 & 28.40 & 38.02 \\
 & \hspace*{1em}GTP (adapted) & 54.87 & 32.72 & 38.73 & 28.19 & 38.77 \\
 & \hspace*{1em}MedARC & 52.00 & 31.24 & 36.87 & 25.30 & 36.59 \\
 & \hspace*{1em}VoluCompose & 52.10 & \textbf{33.61} & 37.29 & 26.51 & 37.49 \\
 & \hspace*{1em}CARVE & \underline{54.97} & \underline{32.87} & \underline{38.90} & \underline{30.39} & \underline{39.31} \\
\cmidrule(lr){2-7}
 & \hspace*{1em}\textbf{ClipForest (Ours)} & \textbf{55.56} & 32.58 & \textbf{39.27} & \textbf{32.23} & \textbf{39.87} \\
\bottomrule
\end{tabular}}
\end{table}

%% file: tables/M3D-VQA-MCQ.tex
\begin{table}[!htbp]
\centering
\caption{\textbf{M3D-VQA accuracy (\%) by question type at 20\% target retention.}
Model order follows \cref{tab:m3d_small}.}
\label{tab:m3d-mcq}
\small
\setlength{\tabcolsep}{15.2pt}
\renewcommand{\arraystretch}{1.07}
\resizebox{\linewidth}{!}{%
\begin{tabular}{l*{6}{c}}
\toprule
\textbf{Method} & \shortstack{\textbf{Plane}\\(1,000)} & \shortstack{\textbf{Phase}\\(1,000)} & \shortstack{\textbf{Organ}\\(1,000)} & \shortstack{\textbf{Abnormality}\\(1,000)} & \shortstack{\textbf{Location}\\(1,000)} & \shortstack{\textbf{Overall}\\(5,000)} \\
\midrule
\rowcolor{gray!15}
\textit{Lingshu-7B} / Vanilla & 97.20 & 57.10 & 54.40 & 60.20 & 54.00 & 64.58 \\
\hspace*{1em}FastV & 94.50 & 38.30 & 53.20 & 57.00 & 54.00 & 59.40 \\
\hspace*{1em}VisionZip & 97.10 & 48.20 & 55.10 & 59.60 & 54.00 & 62.80 \\
\hspace*{1em}FlashVID & 97.30 & 47.60 & 53.70 & 59.20 & 53.40 & 62.24 \\
\hspace*{1em}MedPruner & 96.30 & 48.80 & 54.40 & 58.40 & 53.20 & 62.22 \\
\hspace*{1em}MedARC & 97.40 & \underline{52.50} & \textbf{57.20} & \underline{60.00} & 53.90 & \underline{64.20} \\
\hspace*{1em}VoluCompose & \underline{97.60} & 50.30 & 49.80 & 57.00 & \textbf{54.70} & 61.88 \\
\hspace*{1em}CARVE & \textbf{97.80} & 50.60 & 54.60 & 58.90 & \textbf{54.70} & 63.32 \\
\cmidrule(lr){1-7}
\hspace*{1em}\textbf{ClipForest (Ours)} & 96.70 & \textbf{55.90} & \underline{55.90} & \textbf{60.50} & \underline{54.10} & \textbf{64.62} \\
\midrule
\rowcolor{gray!15}
\textit{Hulu-Med-7B} / Vanilla & 99.20 & 83.80 & 76.80 & 75.80 & 67.20 & 80.56 \\
\hspace*{1em}FastV & \underline{99.10} & 78.60 & 73.00 & 73.90 & 64.20 & 77.76 \\
\hspace*{1em}VisionZip & 98.50 & 75.80 & 72.20 & 73.70 & 63.60 & 76.76 \\
\hspace*{1em}FlashVID & 98.70 & 79.30 & 72.80 & 73.80 & 64.30 & 77.78 \\
\hspace*{1em}MedPruner & 99.00 & 76.10 & 71.80 & 73.90 & 63.40 & 76.84 \\
\hspace*{1em}MedARC & 99.00 & \textbf{80.90} & 73.00 & \underline{74.10} & 63.50 & 78.10 \\
\hspace*{1em}VoluCompose & \underline{99.10} & \underline{80.70} & \underline{73.60} & 73.80 & 64.70 & \underline{78.38} \\
\hspace*{1em}CARVE & \textbf{99.30} & 78.00 & \textbf{73.70} & 73.90 & \underline{65.00} & 77.98 \\
\cmidrule(lr){1-7}
\hspace*{1em}\textbf{ClipForest (Ours)} & \underline{99.10} & \underline{80.70} & \underline{73.60} & \textbf{75.30} & \textbf{66.30} & \textbf{79.00} \\
\bottomrule
\end{tabular}%
}
\end{table}

%% file: tables/AMOS-MM-MCQ.tex
\begin{table}[!htbp]
\centering
\caption{\textbf{AMOS-MM accuracy (\%) by question type at 5\% target retention.}
Model order follows \cref{tab:amos_mm}.}
\label{tab:amos-mcq}
\small
\setlength{\tabcolsep}{7pt}
\renewcommand{\arraystretch}{1.07}
\resizebox{\linewidth}{!}{%
\begin{tabular}{l*{7}{c}}
\toprule
\textbf{Method} & \shortstack{\textbf{Anatomical}\\\textbf{identification}\\(487)} & \shortstack{\textbf{Attribute}\\\textbf{recognition}\\(557)} & \shortstack{\textbf{Quantitative}\\\textbf{assessment}\\(622)} & \shortstack{\textbf{Disease}\\\textbf{analysis}\\(437)} & \shortstack{\textbf{Risk}\\\textbf{evaluation}\\(410)} & \shortstack{\textbf{Therapeutic}\\\textbf{suggestion}\\(274)} & \shortstack{\textbf{Overall}\\(2,787)} \\

\midrule
\rowcolor{gray!15}
\textit{ClinFusion-8B} / Vanilla & 75.15 & 90.31 & 80.39 & 81.01 & 76.83 & 85.04 & 81.49 \\
\hspace*{1em}MedPruner & \underline{73.51} & 86.00 & 76.53 & 75.97 & \underline{71.95} & 80.66 & 77.54 \\
\hspace*{1em}VisionZip & 73.31 & 86.00 & 77.33 & \underline{76.20} & \textbf{72.44} & \underline{82.48} & \underline{77.97} \\
\hspace*{1em}FlashVID & 72.07 & \underline{86.54} & \textbf{78.30} & \textbf{76.66} & 70.00 & \underline{82.48} & 77.79 \\
\hspace*{1em}CARVE & 71.87 & \underline{86.54} & \underline{77.65} & \textbf{76.66} & \textbf{72.44} & 81.39 & 77.86 \\
\cmidrule(lr){1-8}
\hspace*{1em}\textbf{ClipForest (Ours)} & \textbf{73.72} & \textbf{87.43} & \textbf{78.30} & 75.06 & \underline{71.95} & \textbf{82.85} & \textbf{78.33} \\

\midrule
\rowcolor{gray!15}
\textit{Lingshu-7B} / Vanilla & 59.34 & 71.10 & 57.88 & 62.70 & 56.10 & 59.12 & 61.39 \\
\hspace*{1em}MedPruner & 58.11 & \textbf{72.71} & \textbf{59.32} & 62.24 & 54.88 & 58.39 & 61.50 \\
\hspace*{1em}VisionZip & \textbf{59.14} & 71.45 & 58.04 & \textbf{64.53} & 55.85 & 59.12 & \underline{61.72} \\
\hspace*{1em}FlashVID & \underline{58.93} & 70.74 & \underline{58.84} & 62.24 & \textbf{57.80} & 58.03 & 61.54 \\
\hspace*{1em}CARVE & 58.32 & 70.38 & 57.88 & \underline{62.93} & \textbf{57.80} & \underline{59.49} & 61.39 \\
\cmidrule(lr){1-8}
\hspace*{1em}\textbf{ClipForest (Ours)} & \underline{58.93} & \underline{71.99} & 58.20 & 62.24 & \underline{57.07} & \textbf{60.22} & \textbf{61.75} \\

\midrule
\rowcolor{gray!15}
\textit{Hulu-Med-7B} / Vanilla & 67.97 & 80.61 & 67.20 & 68.65 & 61.46 & 74.82 & 70.15 \\
\hspace*{1em}MedPruner & \textbf{65.30} & 79.17 & \underline{66.72} & \underline{63.62} & 56.10 & \underline{69.71} & 67.20 \\
\hspace*{1em}VisionZip & 64.27 & \underline{79.89} & 65.76 & 62.24 & 54.88 & \textbf{70.07} & 66.59 \\
\hspace*{1em}FlashVID & 64.48 & \textbf{80.25} & 66.24 & 62.01 & \underline{57.32} & 68.25 & 66.95 \\
\hspace*{1em}CARVE & \underline{65.09} & 79.71 & \underline{66.72} & 63.16 & \underline{57.32} & 68.61 & \underline{67.28} \\
\cmidrule(lr){1-8}
\hspace*{1em}\textbf{ClipForest (Ours)} & 63.24 & 79.71 & \textbf{66.88} & \textbf{64.07} & \textbf{59.27} & \underline{69.71} & \textbf{67.53} \\
\bottomrule
\end{tabular}%
}
\end{table}